\documentclass[letterpaper]{article}
\usepackage[preprint]{aaai2027}
\usepackage[hyphens]{url}
\usepackage{graphicx}
\usepackage{amsmath}
\usepackage{natbib}
\usepackage{caption}
\usepackage{booktabs,array,tabularx}
\title{Beyond Vertex Interpolation: Mesh-Coupled Residual Appearance for Novel View Synthesis}
\author{
    Jiaxiang Pan\textsuperscript{1}, Ting Wu\textsuperscript{1}, Jianan Fu\textsuperscript{1},
    Xin Ai\textsuperscript{1}, Rui Yang\textsuperscript{2}, Xiaomao Li\textsuperscript{1}\corresponding
}
\affiliations{
    \textsuperscript{1}National Key Laboratory of Maritime Unmanned Swarm Intelligence, Shanghai University\\
    \textsuperscript{2}Institute of Data and Information, Tsinghua Shenzhen International Graduate School, Tsinghua University\\
    lixiaomao@shu.edu.cn
}

\makeatletter
\let\proceedingsnotice\copyright@text
\makeatother
\copyrighttext{%
  \setbox0=\vbox{\hsize=\columnwidth\noindent\footnotesize\proceedingsnotice}%
  \vrule width 0pt height \ht0 depth \dp0}
\begin{document}
\maketitle

\begin{abstract}
Radiance fields based on triangle primitives offer a promising path toward
integrating novel view synthesis (NVS) with standard mesh-based graphics
pipelines. MeshSplatting advances this direction by optimizing opaque,
connected meshes for NVS. 
However, it loses fine-grained appearance details due to the linear 
interpolation of per-vertex attributes within each triangle. 
To overcome this limitation, we present Beyond Vertex Interpolation (BVI),
a residual neural appearance field that recovers high-frequency details 
within each face. To attach residual appearance to visible mesh support, BVI
selects the triangle with the largest alpha-compositing contribution and lifts
its rasterized barycentric coordinates to a 3D point. At the queried surface
points, a hash encoder maps positions to multiresolution spatial features.
A compact MLP decodes these features into degree-3 residual spherical-harmonic coefficients,
which are evaluated along the viewing direction to produce an RGB correction, 
enabling nonlinear appearance variation within each face.
During end-to-end training, an explicit residual loss derived from the discrepancy 
between the ground-truth image and the base rendering supervises the neural field, 
directing this added capacity toward recovering details omitted by the base path. 
Across 13 scenes from Mip-NeRF360, Tanks and Temples,
and Deep Blending, BVI achieves the best mean PSNR, SSIM, and LPIPS among the
compared mesh-based NVS methods, reducing mean LPIPS from 0.310 to 0.260, a
16.1\% relative reduction over the previous state-of-the-art method,
MeshSplatting.
\end{abstract}

\begin{links}
  \link{Code}{https://github.com/pym96/BVI}
\end{links}

\section{Introduction}

Triangle meshes are widely used in conventional graphics because they provide
explicit surface geometry and are well suited to hardware-accelerated
rasterization \citep{akenine2018realtime,kerbl2023gaussian,held2025triangle}.
Building radiance fields on triangle primitives therefore offers a promising
route toward integrating NVS with standard mesh-based graphics pipelines.
Triangle Splatting directly optimizes unstructured triangles with per-face
spherical-harmonic appearance, while the 2D Triangle Splatting renderer supports
barycentric interpolation of per-vertex appearance across differentiable facelets
\citep{held2025triangle,sheng2025twodts}. These methods establish
triangle primitives as differentiable radiance carriers while allowing different
topology and appearance parameterizations.

MeshSplatting moves this direction toward a conventional mesh representation
by optimizing shared vertices and driving the connected triangles toward
opaque surface support \citep{held2025meshsplatting}. However, geometric
regularization shifts photometric burden from geometry to appearance. At a
fixed viewing direction, barycentrically interpolated per-vertex spherical
harmonics yield only linear intra-face variation
\citep{held2025meshsplatting}. Finer intra-face
appearance consequently requires mesh densification, coupling appearance
resolution to mesh resolution and motivating appearance capacity beyond vertex
interpolation \citep{reiser2024binaryopacity}.

Learned surface-appearance representations show that appearance need not be
stored only at mesh vertices or individual primitives
\citep{thies2019deferred,reiser2024binaryopacity,guedon2025milo,
zhang2025neuralshell,rong2025nexels}. By learning a nonlinear field to represent color,
these models can represent variation within a face or
primitive without adding geometry. Several such methods query shared
appearance at rasterized or ray-intersected surface samples, extending spatial
capacity beyond primitive-tied attributes while retaining explicit surface
support \citep{guedon2025milo,zhang2025neuralshell,rong2025nexels}.

\begin{figure}[t]
  \centering
  \includegraphics[width=\linewidth]{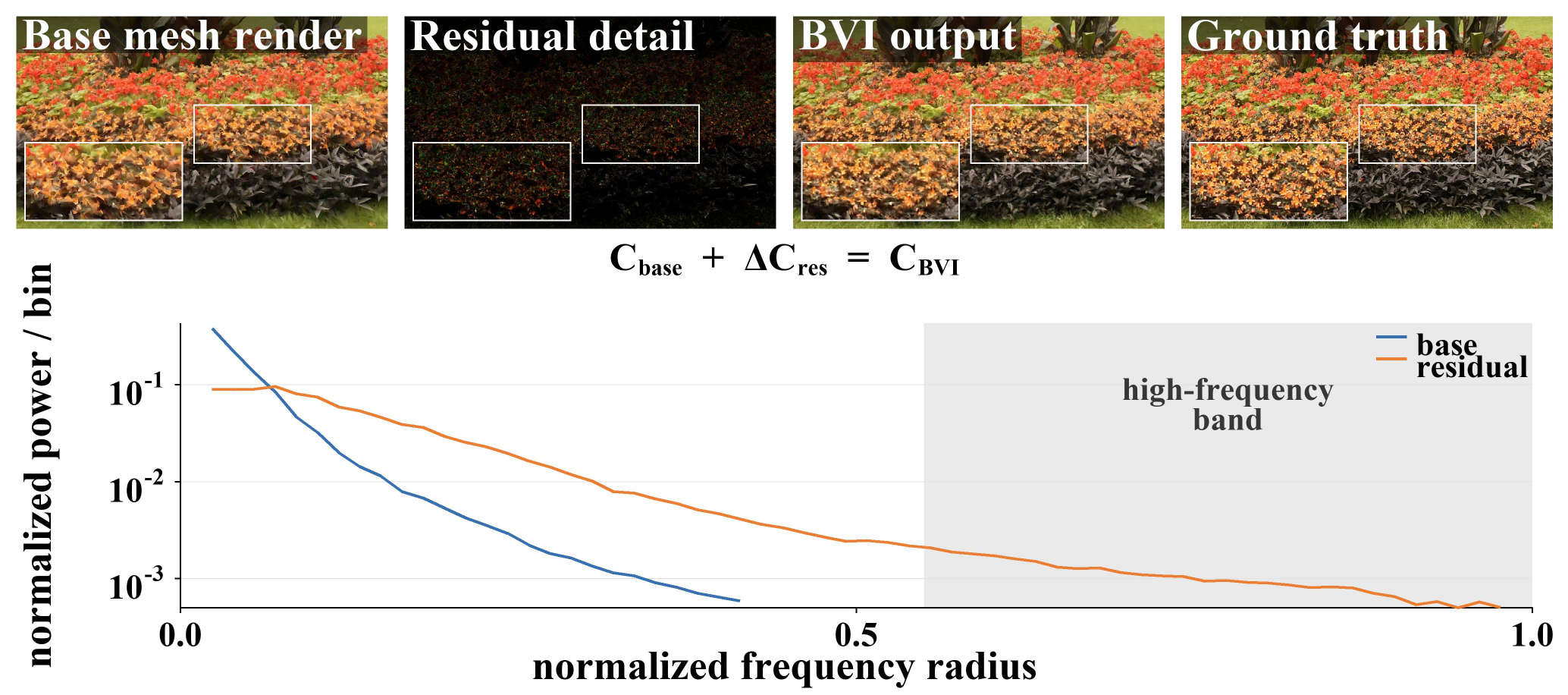}
  \caption{Frequency-domain diagnostic on one local crop. Top: base
  mesh-rendered appearance and the residual contribution. Bottom:
  unit-normalized radial power spectra computed from luminance crops after mean
  removal, Hann windowing, and radial binning. In this crop, the residual
  contribution decays more slowly than the base path and retains relatively more
  high-frequency energy, consistent with compensation for fine local appearance
  variation.}
  \label{fig:teaser}
\end{figure}

Motivated by this appearance capacity gap, we present Beyond Vertex
Interpolation (BVI), a residual neural appearance model that complements rather
than replaces
vertex-interpolated rendering in connected mesh-based NVS. Since the mesh
renderer already provides a
view-dependent appearance estimate, BVI retains it as an explicit base and
uses a surface-based residual appearance field to model only what it leaves
unexplained. Because the added field targets appearance rather than geometry
or visibility, its queries follow the surface decisions already made by the
base renderer. For each rasterization sample, BVI selects the triangle with the
largest alpha-compositing contribution, lifts its barycentric address to a 3D
surface point, and reuses the corresponding contribution weight when composing
the correction. At these mesh-supported queries, a multiresolution hash-grid
field predicts matched degree-3 residual spherical harmonics, expanding
face-local spatial variation. 
The composed rendering objective trains both paths jointly, while an explicit residual
target formed from the ground-truth image and detached base rendering directs
the field toward appearance left unexplained by vertex interpolation. BVI thus
augments appearance on renderer-selected surfaces without introducing
independent geometry, topology, or visibility. As shown in
Figure~\ref{fig:teaser}, the resulting residual contribution retains relatively
more high-frequency energy than the base path, consistent with compensating
fine variation under-represented by vertex interpolation.

\FloatBarrier

\begin{samepage}
Our contributions are:
\begin{enumerate}
\item We introduce BVI, a residual neural appearance model that adds nonlinear
intra-face variation while retaining vertex-interpolated connected-mesh
rendering as an explicit base.
\item We establish renderer-consistent surface attachment by lifting each
dominant contributor's barycentric address for residual lookup and reusing its
compositing weight, without an independent geometry or visibility path.
\item We evaluate BVI on 13 real-world scenes across three public benchmarks,
demonstrating improved novel-view rendering quality over existing mesh-based
methods.
\end{enumerate}
\end{samepage}

\section{Related Work}

\subsection{Mesh Reconstruction for NVS}

Mesh-yielding neural methods first connected implicit radiance fields to
polygonal NVS representations. BakedSDF bakes a hybrid neural volume--surface
representation into a triangle mesh, Binary Opacity Grids extracts a surface
after encouraging its opacity grid to become binary, and \mbox{MobileNeRF}
represents a neural field with textured polygons and a lightweight
view-dependent shader
\citep{yariv2023bakedsdf,reiser2024binaryopacity,chen2023mobilenerf}.
Gaussian-based reconstruction follows a similar derived-mesh pathway. SuGaR
extracts a surface-aligned Gaussian level set with Poisson reconstruction;
2DGS and RaDe-GS fuse rendered depth maps through TSDF; and GOF applies
Marching Tetrahedra to an opacity level set on Gaussian-induced tetrahedral
grids
\citep{guedon2023sugar,huang2024twodgs,zhang2024radegs,Yu2024GOF}.
Across these Gaussian methods, mesh extraction remains a conversion performed
after the primary radiance representation has been optimized.

Optimization-coupled approaches move the mesh closer to the reconstruction
loop. MiLo differentiably extracts a mesh at each iteration and uses it to
couple Gaussian and surface geometry \citep{guedon2025milo}. Earlier
differentiable mesh renderers also optimize polygonal geometry or appearance
from image supervision, but primarily address object-centric reconstruction
\citep{kato2018neuralmeshrenderer,liu2019softras}. Triangle Splatting and 2D
Triangle Splatting instead optimize triangle primitives directly; their
outputs, however, remain disconnected triangle sets rather than shared-topology
meshes \citep{held2025triangle,sheng2025twodts}. MeshSplatting provides our
closest setting by directly optimizing shared vertices and driving a connected
triangle mesh toward opaque surface support \citep{held2025meshsplatting}.

\subsection{Appearance Representations for Mesh-Based NVS}

Once triangles participate in NVS rendering, appearance can be parameterized at
faces or vertices. For a fixed view direction, Triangle Splatting uses
face-constant appearance, whereas 2D Triangle Splatting and MeshSplatting
linearly interpolate per-vertex attributes; MeshSplatting further shares those
attributes across connected faces
\citep{held2025triangle,sheng2025twodts,held2025meshsplatting}. These
parameterizations therefore limit the appearance representable within each
triangle to a constant or barycentrically linear function.

Absolute neural appearance offers a different capacity trade-off. Deferred
Neural Rendering stores neural textures on meshes; Mesh2Tex and neural mesh
texturing learn detailed surface appearance; and IMLS-Splatting and MeshLRM
decode color from texture or triplane features
\citep{thies2019deferred,bokhovkin2023mesh2tex,perla2026neuralmeshtexturing,yang2025imlssplatting,wei2025meshlrm}.
Neural primitive methods likewise evaluate learned appearance at surface or
splatting samples \citep{zhang2025neuralshell,watanabe2026neuralgabor}. Here the
learned texture, field, or decoder is the primary appearance carrier.

MiLo and \mbox{Nexels} provide the closest surface-query precedents. MiLo
separately optimizes an absolute neural color field for mesh-based NVS
evaluation and queries it at rasterized surface points \citep{guedon2025milo}.
Nexels jointly optimizes surfels and a global neural texture queried at
ray--surfel intersections selected by alpha-compositing contribution
\citep{rong2025nexels}. In both cases, the neural field supplies absolute
appearance rather than an additive residual on a connected vertex-interpolated
mesh.

BVI instead retains vertex-interpolated connected-mesh rendering as its base,
so the field predicts only the appearance details missing from the base at
renderer-selected samples. The residual field remains active at inference, so
BVI is neither neural-free nor directly engine-ready.

\begin{figure}[t]
  \centering
  \includegraphics[width=\linewidth]{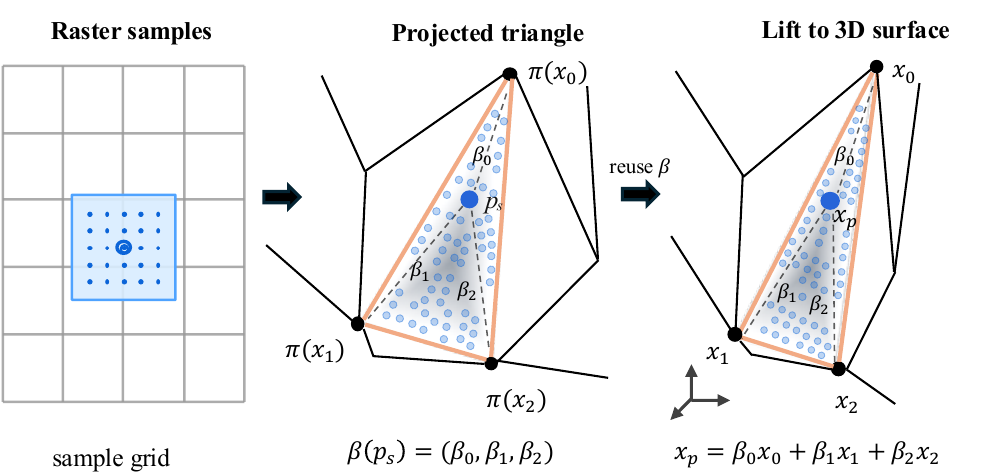}
  \caption{Renderer-consistent surface addressing for residual appearance.
  The renderer evaluates a denser sample grid, chooses the mesh triangle that
  dominates the base compositing signal for each sample, and records a
  perspective-correct barycentric address on the projected triangle. BVI lifts
  this address on the corresponding 3D mesh face, giving the residual branch a
  mesh-supported query point.}
  \label{fig:surface_addressing}
\end{figure}

\section{Methodology}

\begin{figure*}[t]
  \centering
  \includegraphics[width=\textwidth]{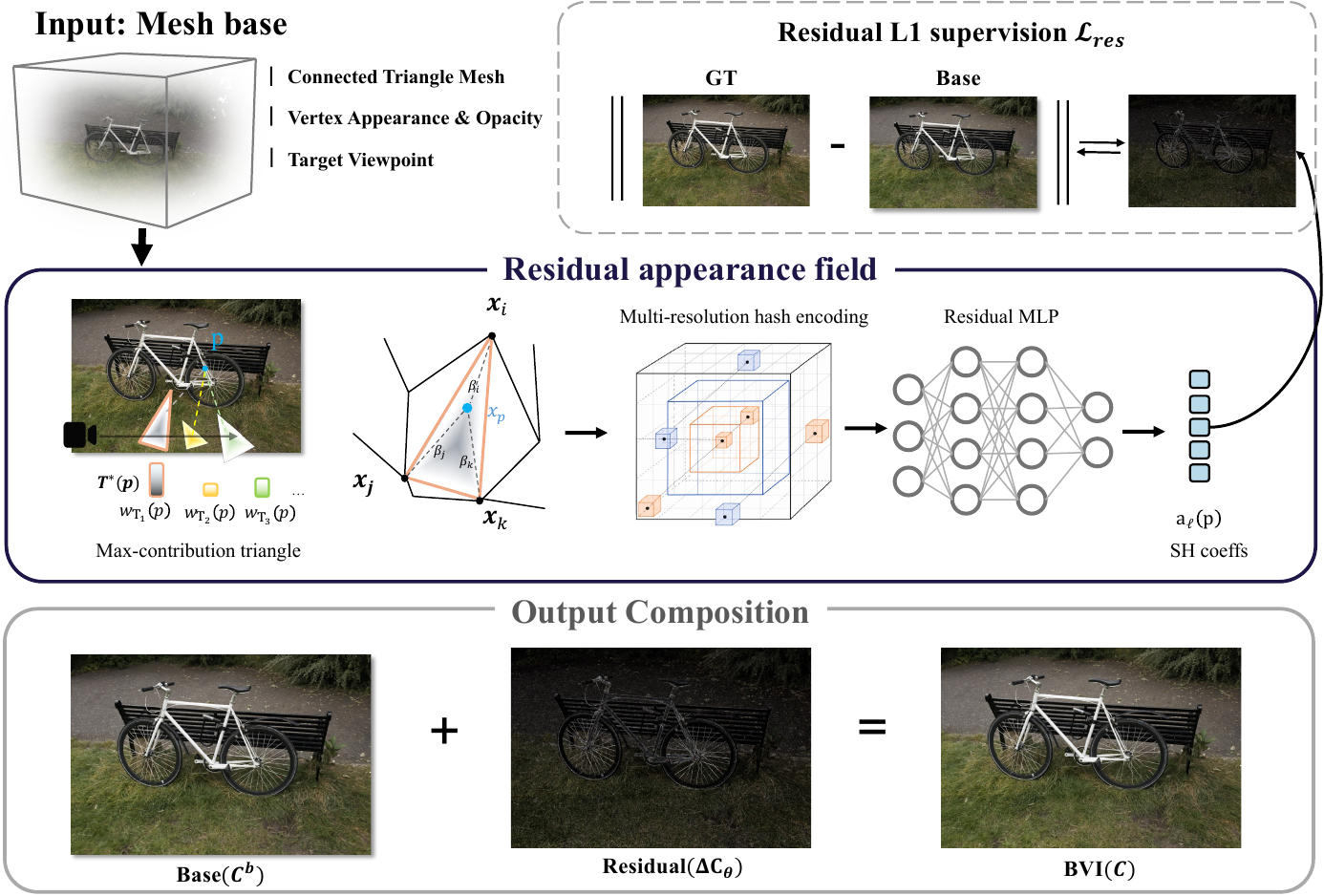}
  \caption{BVI pipeline. Given a target viewpoint and a connected triangle mesh
  with per-vertex appearance and opacity, the base renderer produces
  \(\mathbf{C}^{b}\). For each rendered sample
  \(p\), BVI selects the triangle \(T^{\star}(p)\) with the largest
  alpha-compositing contribution and uses its barycentric coordinates to
  recover the corresponding 3D surface point \(\mathbf{x}_{p}\). A
  multiresolution hash encoder maps \(\mathbf{x}_{p}\) to spatial features,
  which a residual MLP decodes into SH coefficients
  \(\{\mathbf{a}_{\ell}(p)\}\). Their viewing-direction evaluation and
  contribution weighting form \(\Delta\mathbf{C}_{\theta}\), which is added to
  \(\mathbf{C}^{b}\) to produce \(\mathbf{C}\). During training,
  \(\mathcal{L}_{\mathrm{res}}\) matches \(\Delta\mathbf{C}_{\theta}\) to
  \(\mathbf{C}^{\star}-\mathrm{sg}(\mathbf{C}^{b})\).}
  \label{fig:pipeline}
\end{figure*}

\paragraph{Overview.}
Figure~\ref{fig:pipeline} summarizes BVI's dataflow and supervision.
Given a target viewpoint and a connected mesh, the base renderer produces
\(\mathbf{C}^{b}\), while a multiresolution hash encoding and compact MLP
define the residual appearance field. At each renderer-consistent sample
\(p\), BVI selects the candidate \(T^{\star}(p)\) with maximum
alpha-compositing contribution \(w_T(p)\) and lifts its barycentric address
\(\boldsymbol{\beta}(p)\) to \(\mathbf{x}_{p}\). The field predicts residual
SH coefficients \(\{\mathbf{a}_{\ell}(p)\}\), whose directional evaluation
and contribution weighting form \(\Delta\mathbf{C}_{\theta}\), yielding
\(\mathbf{C}=\mathbf{C}^{b}+\Delta\mathbf{C}_{\theta}\). During training,
\(\mathcal{L}_{\mathrm{res}}\) supervises \(\Delta\mathbf{C}_{\theta}\)
against \(\mathbf{C}^{\star}-\mathrm{sg}(\mathbf{C}^{b})\); the inherited mesh
objective supervises \(\mathbf{C}\), and grid regularization controls the
hash-grid representation.

\subsection{Preliminaries}

\paragraph{MeshSplatting.}
We build on the MeshSplatting setting, where a scene is represented as a
connected mesh whose triangles are driven toward opacity during differentiable
rendering \citep{held2025meshsplatting}.
Vertex \(i\) stores position
\(\mathbf{x}_i\in\mathrm{R}^3\), view-dependent appearance parameters
\(\mathbf{c}_i\), and opacity \(o_i\in[0,1]\).
We write \(\mathbf{c}_i(\mathbf{d})\in\mathrm{R}^3\) for the RGB appearance
obtained by evaluating those parameters along viewing direction \(\mathbf{d}\).
A triangle \(T=(i,j,k)\) references three shared vertex indices.
For a rasterization sample \(p\) in the projected triangle, let
\(b_i(p),b_j(p),b_k(p)\) be its screen-space barycentric weights.
These weights give the affine position estimate and the base color,
\begin{subequations}\label{eq:barycentric-interpolation}
\begin{align}
  \mathbf{x}_{T}(p)
  &= \sum_{v\in T}b_v(p)\mathbf{x}_v,
  \label{eq:surface-interpolation} \\
  \mathbf{c}_{T}^{b}(p,\mathbf{d})
  &= \sum_{v\in T}b_v(p)\mathbf{c}_v(\mathbf{d}).
  \label{eq:appearance-interpolation}
\end{align}
\end{subequations}
The base renderer composites these triangle colors into \(\mathbf C^b\).

\paragraph{Instant-NGP.}
To add appearance capacity, we use a standard multiresolution hash-grid
encoding and MLP following Instant-NGP \citep{mueller2022instantngp}.
Let \(\gamma_{\theta}(\mathbf{x})\) denote the concatenated hash-grid features
of a 3D coordinate \(\mathbf{x}\), and let \(M_{\theta}\) denote the compact
MLP, where \(\theta\) collectively denotes all trainable hash-grid and MLP
parameters. The composition
\(F_{\theta}(\mathbf{x})=M_{\theta}(\gamma_{\theta}(\mathbf{x}))\)
defines a continuous 3D appearance field evaluated at rasterized mesh
surface points.

\subsection{Mesh-Coupled Residual Appearance}

\paragraph{Surface attachment.}
At sample \(p\), overlapping triangles can contribute different amounts to the
base color. For each candidate \(T\) with rasterized opacity \(\alpha_T(p)\),
we compute its front-to-back compositing weight and select the dominant triangle,
\begin{subequations}\label{eq:carrier-selection}
\begin{align}
  w_T(p)
  &=
  \alpha_{T}(p)
  \prod_{S \prec T} \left(1-\alpha_{S}(p)\right),
  \label{eq:compositing-contribution} \\
  T^{\star}(p)
  &=
  \arg\max_{T}
  w_T(p).
  \label{eq:dominant-carrier}
\end{align}
\end{subequations}
where \(S\prec T\) indexes triangles processed before \(T\). A sample is
eligible for a field query if its carrier is valid and
\(w^\star(p)=w_{T^\star(p)}(p)>0.1\). Other samples receive zero correction.
For an eligible carrier \(T^\star(p)=(i,j,k)\), the rasterizer exports a
barycentric address. In the perspective-correct implementation, it divides
the screen-space weights by the respective clip-space \(w\) values and
renormalizes them to obtain \(\boldsymbol\beta(p)\)
(Figure~\ref{fig:surface_addressing}). Lifting the address yields
\begin{equation}
  \mathbf{x}_p
  = \beta_i(p)\mathbf{x}_i
  + \beta_j(p)\mathbf{x}_j
  + \beta_k(p)\mathbf{x}_k .
\label{eq:surface-lifting}
\end{equation}
The field address is recomputed from the current vertices on every forward
pass. This ties the query to the same triangle that supplied its weight,
rather than to an average depth across triangles. Consider two overlapping
faces: the nearer one attenuates the farther face but need not contribute
the most color itself. Looking up the nearer face while using the farther
face's weight would then assign a correction to the wrong surface.
Equation~\eqref{eq:carrier-selection} uses one face for both operations.
The exported address controls the field lookup, not the vertex colors
used by the base compositor in Eq.~\eqref{eq:appearance-interpolation}.

\paragraph{Residual appearance decoding.}
At \(\mathbf{x}_p\), the MLP maps the interpolated hash-grid features to
one RGB coefficient \(\mathbf a_\ell(p)\) per spherical-harmonic (SH) basis
function. Degree 3 gives \(B_{\mathrm{SH}}=16\) basis functions.
Evaluating them along view direction \(\mathbf d\) gives the signed RGB correction,
\begin{equation}
  \Delta\mathbf{c}_{\theta}(p,\mathbf{d})
  = \sum_{\ell=1}^{B_{\mathrm{SH}}} Y_{\ell}(\mathbf{d})\,
    \mathbf{a}_{\ell}(p).
\label{eq:sample-correction}
\end{equation}
\paragraph{Appearance composition.}
Multiplying \(\Delta\mathbf c_\theta(p,\mathbf d)\) by \(w^\star(p)\)
scales the correction by the carrier's share of the rendering.
These weighted corrections form the residual image \(\Delta\mathbf C_\theta\).
All contributing triangles remain in the base, including the selected one.
Thus a zero field recovers the base rendering exactly; predicting an absolute
RGB color at the lookup point would instead require subtracting that face's
original contribution. In particular, a weakly contributing face cannot
inject its full predicted RGB into the image: the same transmittance that
attenuates its vertex color also attenuates its correction. The final image is
\begin{equation}
  \mathbf{C}
  = \mathbf{C}^{b} + \Delta\mathbf{C}_{\theta}.
\label{eq:bvi-composition}
\end{equation}
\paragraph{Rasterization sampling.}
At renderer scale \(s\), the same camera frustum covers an \(sH\times sW\)
framebuffer. The renderer selects a carrier and tests eligibility separately
at each of the \(s^2\) subpixel locations per output pixel. After composition,
area averaging returns the image to \(H\times W\) for supervision or evaluation.
Carrier selection precedes averaging: subpixels on opposite sides of an
occlusion boundary can query different triangles even though their colors
end up in one output pixel. Increasing the rasterization scale therefore
changes the samples available to the field. It is not equivalent to
increasing the number of mesh vertices.

\begin{table*}[!t]
  \centering
  \small
  \setlength{\tabcolsep}{2.2pt}
  \begin{tabular*}{\textwidth}{@{\extracolsep{\fill}}l|ccc|ccc|ccc@{}}
    \hline
    Dataset
    & \multicolumn{3}{c|}{Mip-NeRF360}
    & \multicolumn{3}{c|}{Tanks \& Temples}
    & \multicolumn{3}{c}{Deep Blending} \\
    Method
    & PSNR$\uparrow$ & SSIM$\uparrow$ & LPIPS$\downarrow$
    & PSNR$\uparrow$ & SSIM$\uparrow$ & LPIPS$\downarrow$
    & PSNR$\uparrow$ & SSIM$\uparrow$ & LPIPS$\downarrow$ \\
    \hline
    2DGS
    & 15.36 & 0.498 & 0.474
    & 14.23 & 0.570 & 0.485
    & 17.46 & 0.713 & 0.556 \\
    GOF
    & 20.78 & 0.573 & 0.465
    & \textbf{21.69} & 0.690 & 0.326
    & 27.44 & 0.808 & 0.255 \\
    RaDe-GS
    & 23.56 & 0.668 & 0.361
    & 20.51 & 0.659 & 0.344
    & 26.74 & 0.796 & 0.262 \\
    MiLo
    & 24.09 & 0.688 & 0.323
    & 21.46 & 0.706 & 0.348
    & \textbf{28.04} & 0.834 & \textbf{0.229} \\
    MeshSplatting
    & 24.78 & 0.728 & 0.310
    & 20.52 & 0.745 & 0.287
    & 27.01 & 0.842 & 0.333 \\
    \hline
    MS \(1{\to}2\)
    & 24.56 & 0.717 & 0.337
    & 20.35 & 0.745 & 0.291
    & 26.94 & 0.846 & 0.335 \\
    Replacement
    & 24.41 & 0.751 & 0.267
    & 20.39 & 0.766 & 0.247
    & 26.78 & \textbf{0.863} & 0.289 \\
    BVI (ours)
    & \textbf{25.09} & \textbf{0.758} & \textbf{0.257}
    & 20.80 & \textbf{0.771} & \textbf{0.234}
    & 27.25 & 0.861 & 0.296 \\
    \hline
  \end{tabular*}
  \caption{Novel-view rendering quality under the mesh-oriented evaluation of
  MiLo \citep{huang2024twodgs,Yu2024GOF,zhang2024radegs,guedon2025milo,held2025meshsplatting}.
  The upper block reports published results. The three local runs below
  each optimize their own mesh and use \(1{\to}2\) train/test scales.}
  \label{tab:main_benchmark}
\end{table*}

\subsection{Training the Mesh and the Field}

\paragraph{Photometric supervision.}
Let \(\mathbf{C}^{\star}\) be the ground-truth image.
Define the photometric terms
\(\mathcal{D}_{1}=\|\mathbf{C}-\mathbf{C}^{\star}\|_{1}\) and
\(\mathcal{D}_{\mathrm{SSIM}}
=1-\mathrm{SSIM}(\mathbf{C},\mathbf{C}^{\star})\), denoting the image-level
\(L_1\) and structural dissimilarities, respectively.
The composed image is trained with the same image reconstruction term used by
the inherited mesh renderer,
\begin{equation}
  \mathcal{L}_{\mathrm{img}}
  =
  (1-\lambda_{\mathrm{ssim}})\mathcal{D}_{1}
  + \lambda_{\mathrm{ssim}}\mathcal{D}_{\mathrm{SSIM}} .
\label{eq:image-reconstruction}
\end{equation}
where \(\lambda_{\mathrm{ssim}}=0.2\) is the inherited weight balancing the
two photometric terms.
For the auxiliary \(L_1\) term, we detach the current base rendering and write
the target for the correction as
\begin{equation}
  \mathbf{R}^{\star}
  =
  \mathbf{C}^{\star} - \mathrm{sg}(\mathbf{C}^{b}) .
\label{eq:residual-target}
\end{equation}
The predicted image-level residual is supervised against this target,
\begin{equation}
  \mathcal{L}_{\mathrm{res}}
  =
  \|\Delta\mathbf{C}_{\theta}-\mathbf{R}^{\star}\|_{1} ,
\label{eq:residual-supervision}
\end{equation}
Subtracting the detached base in Eq.~\eqref{eq:residual-target} introduces
no new observation. With the same image operators on both paths,
\(\Delta\mathbf C_\theta-\mathbf R^\star\) has the value
\(\mathbf C-\mathbf C^\star\); the two \(L_1\) terms give the field the
same unweighted gradient. Their gradients to the mesh differ.
Stop-gradient blocks the path through the base target, and the lookup
position \(\mathbf x_p\) and exported weight \(w^\star(p)\) are detached.
The auxiliary term thus increases the field's share of the photometric
gradient without pulling the base toward a second target. The equivalence
need not hold if the two paths use different downsampling operators.

\paragraph{Grid regularization.}
Following Nexels \citep{rong2025nexels}, we control the magnitude of the
multiresolution representation with a scale-weighted grid regularizer,
\begin{equation}
  \mathcal{L}_{\mathrm{grid}}
  =
  \sum_{q=1}^{L}
  r_{q}^{-3}\|\mathbf{G}_{q}\|_{F}^{2},
\label{eq:grid-regularization}
\end{equation}
where \(L\) is the level count; at level \(q\), \(\mathbf{G}_{q}\) is the hash
table, \(r_q\) its resolution, and \(\|\cdot\|_F\) the Frobenius norm.
The factor \(r_q^{-3}\) places a larger penalty on coefficients at coarse levels.

\paragraph{Training losses.}
The mesh objective \(\mathcal{L}_{\mathrm{mesh}}(\mathbf{C},\mathbf{C}^{\star})\)
evaluates Eq.~\eqref{eq:image-reconstruction} on the composed rendering and
retains MeshSplatting's opacity, depth, and normal regularizers and schedules
\citep{held2025meshsplatting}.
BVI augments this objective with the residual supervision in
Eq.~\eqref{eq:residual-supervision} and the grid regularization in
Eq.~\eqref{eq:grid-regularization},
\begin{equation}
  \mathcal{L}
  =
  \mathcal{L}_{\mathrm{mesh}}
  +\lambda_{\mathrm{res}}\mathcal{L}_{\mathrm{res}}
  +\lambda_{\mathrm{grid}}\mathcal{L}_{\mathrm{grid}} .
\label{eq:training-objective}
\end{equation}
We use \(\lambda_{\mathrm{res}}=0.5\) and \(\lambda_{\mathrm{grid}}=0.01\)
for all scenes. With common image operators, the auxiliary term raises the field's effective \(L_1\)
coefficient from 0.8 to 1.3. The base retains its \(L_1\) coefficient of
0.8, and the SSIM coefficient remains 0.2.

\begin{figure*}[t]
  \centering
  \includegraphics[width=\textwidth]{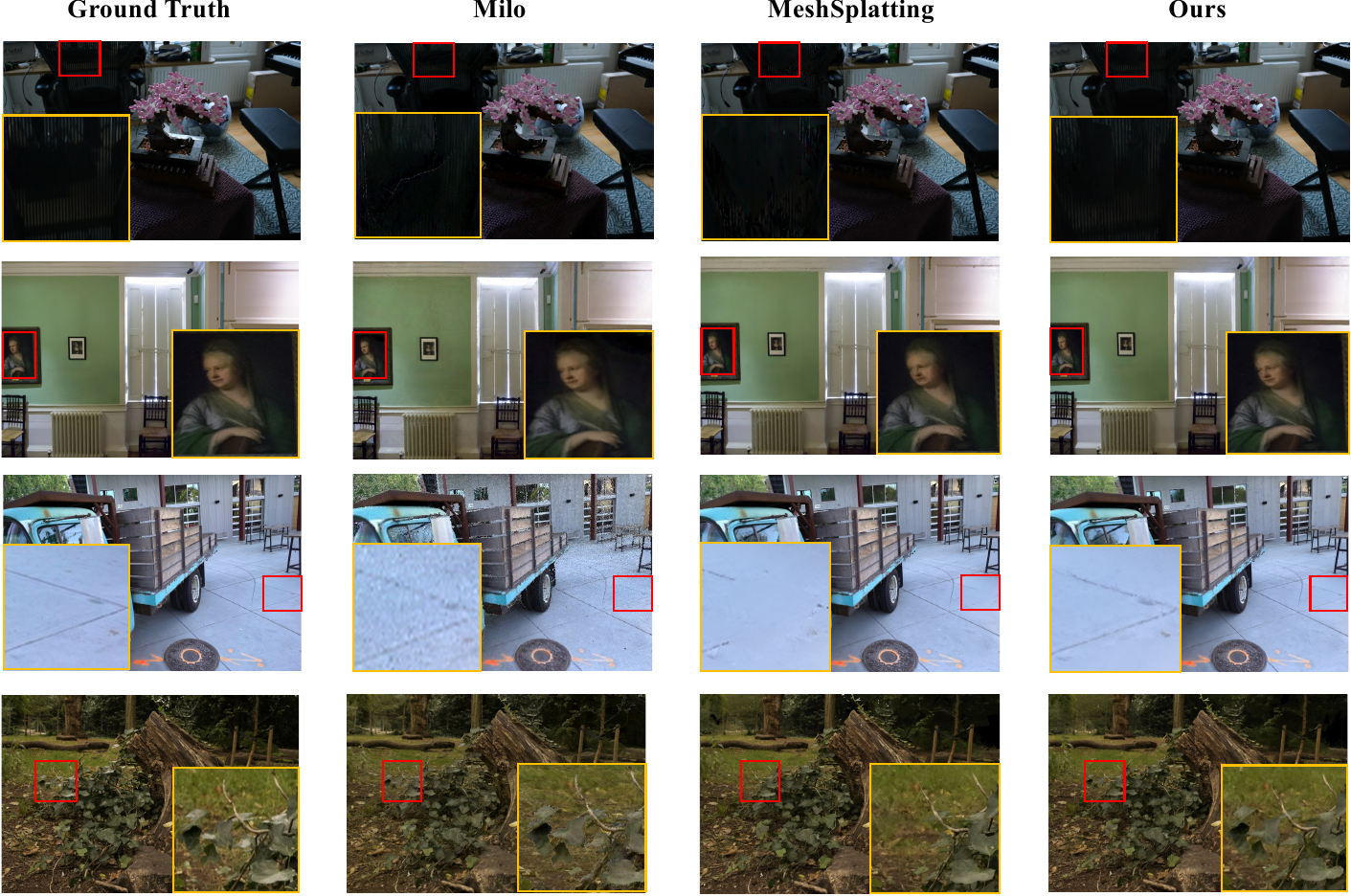}
  \caption{Qualitative comparison on real-world scenes. BVI restores sharper
  local detail than MeshSplatting under the matched evaluation protocol; MiLo
  is included as a mesh-oriented reference.}
  \label{fig:detail_crops}
\end{figure*}

\section{Experiments}

\paragraph{Overview.}
We evaluate BVI on Mip-NeRF360, Tanks and Temples, and Deep Blending
\citep{barron2022mipnerf360,knapitsch2017tanks,hedman2018deepblending}.
Following the mesh-based NVS protocol of MiLo \citep{guedon2025milo},
we compare rendered views with held-out photographs using PSNR, SSIM,
and LPIPS. These metrics assess image quality rather than mesh accuracy.
We first compare BVI with mesh-based methods and a variant that replaces
the selected triangle's color instead of correcting it. We then vary the
mesh vertex budget, the field's supervision, where the field is queried,
and which triangle carries the correction. The controlled experiments
use an NVIDIA A100 40GB GPU; the supplement reports the implementation
details and computational costs (Sec.~2.1).

\subsection{Experiment Setup}

The benchmark comprises nine Mip-NeRF360 scenes, two Tanks and Temples
scenes, and two Deep Blending scenes. We average each metric over held-out
views within a scene, then give all 13 scenes equal weight. The local runs
in Table~\ref{tab:main_benchmark} train at renderer scale 1 and evaluate at
scale 2 (\(1{\to}2\)).
PSNR measures pixelwise fidelity, SSIM compares local structure, and
VGG-LPIPS measures feature-space discrepancy. We report all three because
a perceptual improvement need not increase PSNR. Each scene score averages
test views rendered from the same trained checkpoint.

\paragraph{Implementation.}
We train for 30k iterations. The hash grid has 16 levels spanning resolutions
16 to 512, with two features per level and up to \(2^{21}\) entries per level.
The MLP uses two width-64 ReLU layers and outputs 48 SH coefficients.
The archived renderers use two conventions for the field address.
In the affine implementation, the field reads the point interpolated by the
screen-space weights; the perspective-correct implementation uses
Eq.~\eqref{eq:surface-lifting}. The two coincide when the vertices have the
same clip-space \(w\), but can sample different points on a slanted face.
Replacement uses affine queries. The binary used for the historical BVI
benchmark runs could not be identified.

\subsection{Benchmark Comparison}

In Table~\ref{tab:main_benchmark}, BVI improves all three metrics over
MeshSplatting at matched scales in each dataset. Mean LPIPS across the
13 scenes falls from 0.329 to 0.260; Mip-NeRF360 shows the largest
dataset-level change (0.337 to 0.257). Among the published methods, MiLo
retains the highest PSNR and lowest LPIPS on Deep Blending.
Figure~\ref{fig:detail_crops} compares independently optimized meshes;
supplementary Table~8 isolates appearance by holding geometry and
visibility fixed.

\subsection{Ablations}

\paragraph{Residual addition has lower mean LPIPS than replacement.}
Replacement predicts the selected triangle's color instead of adding a
correction; its compositing weight and the other triangles' contributions
are unchanged. In Table~\ref{tab:main_benchmark}, BVI has lower LPIPS on
Mip-NeRF360 and Tanks and Temples, while Replacement has lower LPIPS on
Deep Blending (0.289 versus 0.296). Across all 13 scenes, mean LPIPS is
0.267 for Replacement and 0.260 for BVI. Each method learns its own mesh,
and only BVI uses auxiliary residual supervision during training.

To compare the rules directly, we freeze each BVI mesh, including its
opacity and vertex colors, and train two fresh fields. Both start from the
same weights and see the same cameras for 30k updates, with perspective-correct
queries and no auxiliary loss. On this shared base, adding a residual gives
0.265 mean LPIPS versus 0.273 for replacing the selected color. Addition
has higher PSNR on all 13 scenes, but replacement has higher SSIM and
lower LPIPS on both Deep Blending scenes (supplementary Tables~4--5).
Both refits start from geometry and vertex colors learned with BVI's
additive field.

\paragraph{The absolute field reaches 0.273 mean LPIPS without vertex colors.}
Local replacement leaves the colors of unselected triangles in the
composite. In the absolute-field control, we instead freeze geometry and
opacity, disable every vertex SH coefficient, and refit the field for 30k
steps. Unselected triangles contribute opacity alone. At eligible samples,
the field supplies RGB on top of the transmitted background. It reaches 24.120 PSNR,
0.757 SSIM and 0.273 LPIPS (supplementary Table~6). Local replacement
reaches the same rounded LPIPS with the unselected triangles' original
colors still in the rendering.

\begin{table}[tb]
  \centering
  \small
  \setlength{\tabcolsep}{2.2pt}
  \begin{tabular*}{\columnwidth}{@{\extracolsep{\fill}}lccccc@{}}
    \hline
    Method & Scale & PSNR$\uparrow$ & SSIM$\uparrow$ & LPIPS$\downarrow$ & Size$\downarrow$ \\
    \hline
    MS 4M & \(4{\to}4\) & 24.44 & 0.748 & 0.319 & \textbf{702.9} \\
    MS 10M & \(4{\to}4\) & 24.49 & 0.755 & 0.307 & 902.3 \\
    BVI & \(1{\to}2\) & \textbf{24.76} & \textbf{0.776} & \textbf{0.260} & 805.0 \\
    \hline
  \end{tabular*}
  \caption{Native-scale capacity stress test over 13 scenes.
  MeshSplatting uses \(4{\to}4\), whereas BVI uses \(1{\to}2\). Budgets denote
  configured max points; size is checkpoint footprint (MiB).}
  \label{tab:mesh_capacity_stress}
\end{table}

\paragraph{A larger vertex budget narrows the mean LPIPS gap to BVI.}
If more vertices sufficed, densifying MeshSplatting at the matched
\(1{\to}2\) scales should close the gap. Raising its budget from 4M to
10M changes mean LPIPS from 0.329 to 0.319, versus 0.260 for BVI.
The trend differs by dataset: MS improves from 0.337 to 0.321 on
Mip-NeRF360 but worsens from 0.291 to 0.298 on Tanks and Temples
(supplement, Table~3). The 4M and 10M settings cap the number of vertices
available during training.

Table~\ref{tab:mesh_capacity_stress} separately tests MeshSplatting at
its native \(4{\to}4\) scale. Here the same budget increase lowers mean
LPIPS from 0.319 to 0.307. The comparison with BVI at \(1{\to}2\) varies
both the appearance model and the rasterization scale.

\paragraph{The auxiliary loss lowers mean LPIPS from 0.261 to 0.260.}
In Table~\ref{tab:supervision_target}, the field trained through the composed
image gives 0.261 LPIPS, compared with 0.329 for MS. Adding the detached
residual term gives 0.260. Supervising the \emph{correction alone}
against the full ground-truth image gives 0.379 LPIPS: the field learns
to predict colors that the mesh already contributes to the composed image.

\begin{table}[htb]
  \centering
  \small
  \setlength{\tabcolsep}{2pt}
  \begin{tabular*}{\linewidth}{@{\extracolsep{\fill}}lccc@{}}
    \hline
    Variant & PSNR$\uparrow$ & SSIM$\uparrow$ & LPIPS$\downarrow$ \\
    \hline
    MS \(1{\to}2\) & 24.276 & 0.741 & 0.329 \\
    Shared image loss & 24.721 & 0.776 & 0.261 \\
    GT target for \(\Delta\mathbf C_\theta\) & 21.999 & 0.665 & 0.379 \\
    Residual target (BVI) & \textbf{24.760} & \textbf{0.776} & \textbf{0.260} \\
    \hline
  \end{tabular*}
  \caption{Branch supervision under the matched \(1{\to}2\) protocol,
  averaged over 13 scenes. All field variants use the same additive rendering;
  the rows differ in the auxiliary supervision applied to the correction.}
  \label{tab:supervision_target}
\end{table}

\paragraph{Per-sample queries score best on all three image metrics.}
Table~\ref{tab:query_granularity} compares one query per eligible sample
with reusing coefficients within a face. Interpolating four anchors uses
47\% as many queries and yields 0.370 LPIPS. A single centroid uses 4\%
and yields 0.389. Sample-wise lookup yields 0.260 and lets each location
access its own hash-grid features. All three variants use the same triangle
count. At the centroid setting all eligible samples on
one face share a coefficient vector, although their compositing weights
and viewing directions can still differ. Four anchors allow the
coefficients to vary over the face, but an interior sample still uses
interpolated coefficients rather than its own field lookup. The ratio in
Table~\ref{tab:query_granularity} counts field queries per image relative
to sample-wise lookup.

\begin{table}[htb]
  \centering
  \small
  \setlength{\tabcolsep}{0pt}
  \begin{tabular*}{\linewidth}{@{\extracolsep{\fill}}lcccc@{}}
    \hline
    Query & Ratio$\downarrow$ & PSNR$\uparrow$ & SSIM$\uparrow$ & LPIPS$\downarrow$ \\
    \hline
    Sample & 1.00 & \textbf{24.76} & \textbf{0.776} & \textbf{0.260} \\
    4-anchor & 0.47 & 23.75 & 0.687 & 0.370 \\
    Centroid & \textbf{0.04} & 23.25 & 0.656 & 0.389 \\
    \hline
  \end{tabular*}
  \caption{Query count relative to sample-wise lookup and resulting
  rendering quality. The four anchors are the three vertices and the centroid.
  Applying the four-anchor rule to the trained field at evaluation
  reproduces the reported metrics to the precision shown.}
  \label{tab:query_granularity}
\end{table}

\begin{figure}[t]
  \centering
  \includegraphics[width=\linewidth]{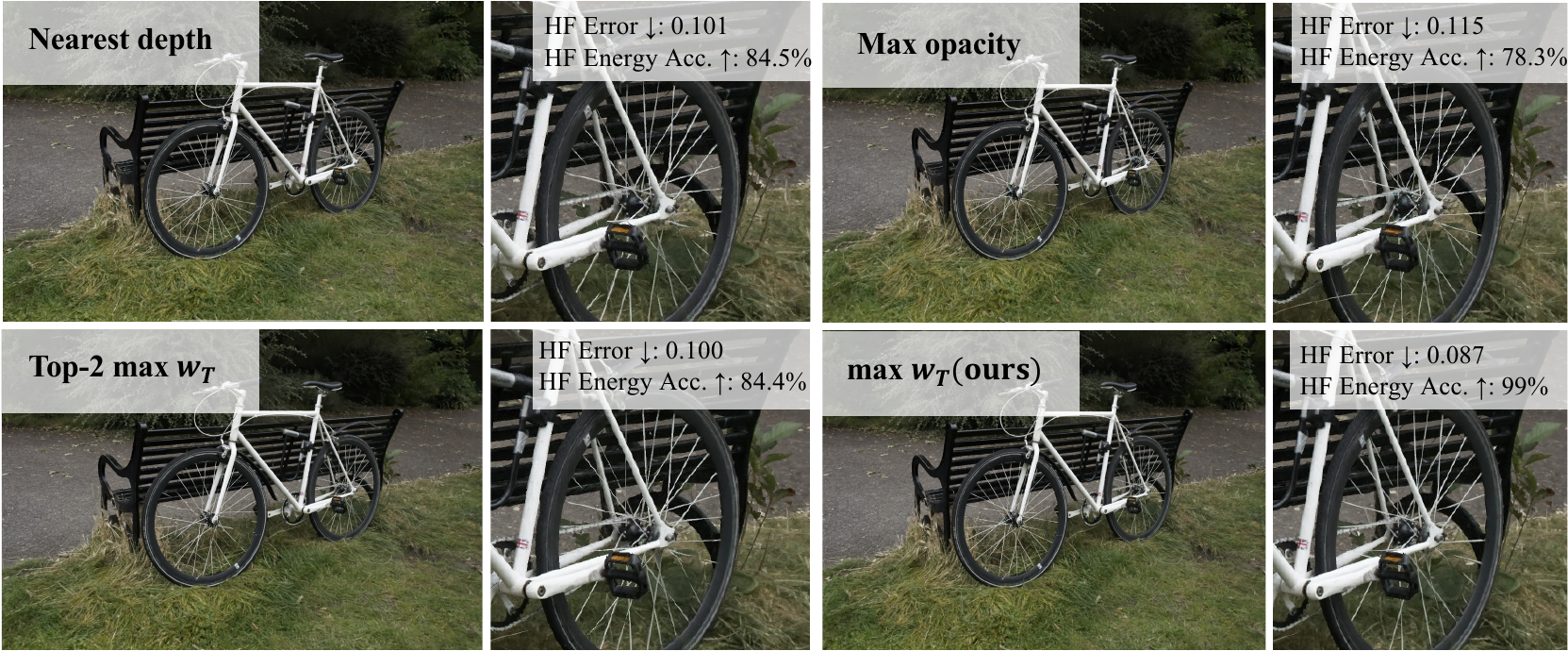}
  \caption{The max-\(w_T\) carrier preserves more residual detail than
  depth-only or opacity-only selection.}
  \label{fig:candidate_selection_ablation}
\end{figure}

\paragraph{The highest-weight triangle gives the lowest LPIPS of the four rules.}
Table~\ref{tab:candidate_selection} compares four rules for attaching a
correction to overlapping faces. Selecting the maximum contribution gives
0.260 LPIPS, compared with 0.279 for nearest depth, 0.287 for maximum
opacity, and 0.263 for the top two contributions. The single-carrier rule
accounts for both local opacity and transmittance through preceding triangles.
The top-two row is a rendering comparison; its original training
protocol is unverified. Figure~\ref{fig:candidate_selection_ablation}
shows the same wheel under all four rules.

\begin{table}[htb]
  \centering
  \small
  \setlength{\tabcolsep}{0pt}
  \begin{tabular*}{\linewidth}{@{\extracolsep{\fill}}lcccc@{}}
    \hline
    Selection rule & $k_{\mathrm{sel}}$ & PSNR$\uparrow$ & SSIM$\uparrow$ & LPIPS$\downarrow$ \\
    \hline
    Nearest depth & 1 & 24.51 & 0.759 & 0.279 \\
    Max opacity & 1 & 24.42 & 0.755 & 0.287 \\
    Max contribution \(w_T\) (default) & 1 & \textbf{24.76} & \textbf{0.776} & \textbf{0.260} \\
    Top-2 contribution \(w_T\) & 2 & 24.65 & 0.773 & 0.263 \\
    \hline
  \end{tabular*}
  \caption{Rendering quality by carrier rule.
  \(k_{\mathrm{sel}}\) is the number of selected triangles.}
  \label{tab:candidate_selection}
\end{table}

\paragraph{The field improves on vertex-color refits in SSIM and LPIPS.}
The meshes in Figure~\ref{fig:detail_crops} were optimized separately, so
their images cannot tell us how much of a difference comes from geometry.
We therefore render each of the 13 BVI checkpoints twice, with its field
off and on, without changing geometry, opacity or cameras. Simply turning
the field off disadvantages the stored vertex colors: they were learned
alongside the field. In a third rendering we leave the field off but
refit the vertex SH coefficients for 30k steps, keeping visibility fixed.

Across 378 held-out views, with each scene weighted equally, refitting
reduces mean LPIPS from 0.389 to 0.354. Rendering the same meshes with
their original field gives 0.264 in the same affine renderer
(supplementary Table~8). Refitting vertex colors also raises mean PSNR
from 23.182 to 24.130 dB and SSIM from 0.655 to 0.715. With the original
field active, the same checkpoints reach 24.692 dB and 0.773 SSIM.
The field has higher SSIM and lower LPIPS than the refit on every scene.
The SH refit gives higher PSNR only on \emph{flowers}. The three renderings
share the same visible triangles at each camera pose, isolating the effect
of the color representation.

The field improved rendering on a mesh trained by MeshSplatting alone.
With the \emph{bicycle} mesh frozen, 30k field-only updates without auxiliary
supervision reduced LPIPS from 0.402 to 0.316 on 25 held-out views.

\section{Conclusion}

BVI extends vertex-interpolated appearance with a renderer-attached residual
field, enabling nonlinear intra-face variation while retaining mesh-defined
geometry and visibility. Across benchmarks, BVI achieves better average
rendering quality than the compared mesh-based NVS methods.

\paragraph{Limitations.}
BVI inherits errors in the underlying mesh because its residual branch changes
appearance rather than geometry. Its online decoder reduces rendering speed,
and the effectiveness of BVI with other differentiable mesh-rendering
pipelines remains to be evaluated.

\section*{Acknowledgments}
This work is supported by the National Science Fund for Distinguished Young
Scholars of China [Grant No. 62225308] and the Shanghai Technical Service
Computing Center of Science and Engineering, Shanghai University.

\bibliography{aaai2027}

\twocolumn[{\centering\LARGE\bfseries Appendix\par\medskip}]
\flushbottom
\setcounter{section}{0}
\setcounter{table}{0}
\setcounter{figure}{0}
\setcounter{equation}{0}

\newcommand{\lead}[1]{\paragraph{#1}}
\newcommand{\panel}[1]{\subsection{#1}}
\newcommand{\tcaption}[2]{\captionof{table}{#1}\label{#2}}
\newcommand{\fcaption}[2]{\captionof{figure}{#1}\label{#2}}
\newenvironment{sheettable}{\par\smallskip\noindent\begin{minipage}{\columnwidth}\centering\small\setlength{\tabcolsep}{2pt}}{\end{minipage}\par\smallskip}
\section{Where the Field Gets Its Supervision}
A triangle interpolates its vertex colors; BVI queries a field inside the
triangle to add detail between vertices. Does the field need a separate
target to learn this correction? Main Table~3 compares the same additive
renderer with and without auxiliary supervision.

\lead{Evaluation protocol.}
We average PSNR, SSIM and VGG-LPIPS over held-out views within each scene,
then give each scene equal weight: nine from Mip-NeRF360, two from Tanks
and Temples and two from Deep Blending. Per-scene results describe variation
across scenes, not repeated training seeds. Table~\ref{tab:supp_impl_recipe}
gives the training settings for the full BVI model.
\begin{sheettable}
\begin{tabularx}{\linewidth}{@{}>{\raggedright\arraybackslash}p{.23\linewidth}>{\raggedright\arraybackslash}X@{}}
\toprule
Component & Matched training configuration \\
\midrule
Mesh and sampling & Degree-3 vertex SH; train at \(1\times\), evaluate at \(2\times\) and area-average to the target resolution; 30k updates.\\
Field address & One query per eligible internal sample on the triangle with the largest compositing weight \(w_T\); gate \(w_T>0.1\).\\
Hash grid & 16 levels from resolution 16 to 512; 2 features per level; up to \(2^{21}\) entries per level.\\
Decoder & 32 inputs; two width-64 ReLU layers; 48 outputs (three channels of degree-3 SH); unlock one SH degree every 1k steps up to degree 3.\\
Optimization & Adam, \(\epsilon=10^{-15}\); grid and MLP learning rates \(10^{-3}\to10^{-5}\). Grid regularizer weight 0.01.\\
Randomness & Python, NumPy and PyTorch seed 0; camera order 7; MLP initialization 1337; stochastic mesh sampling 1.\\
\bottomrule
\end{tabularx}
\tcaption{Full BVI configuration. \(1{\to}2\) denotes the training and test rasterization scales, not two training stages.}{tab:supp_impl_recipe}
\end{sheettable}
\lead{One image error, two gradient paths.}
Let \(B\) be the base RGB image, \(D_\theta\) the rendered correction and
\(Y\) the target. The shared loss compares \(B+D_\theta\) with \(Y\).
With the same image operators on both paths, the auxiliary term in main
Eq.~(8) has the same value:
\[
 \|D_\theta-(Y-\mathrm{sg}(B))\|_1
   = \|(B+D_\theta)-Y\|_1 .
\]
Both expressions give the same unweighted field gradient. The auxiliary
path stops gradients through \(B\); the field lookup and its compositing
weight are also detached from the mesh. Its coefficient of 0.5 therefore
raises the field's effective \(L_1\) weight from 0.8 to 1.3, while the
base keeps 0.8 and the shared SSIM term keeps 0.2. This equivalence does
not extend to arbitrary resizing: area and bilinear filtering gave equal
field gradients at exact \(2\times\) downsampling in a float64 check, but
not at \(3\times\) or \(4\times\).

\lead{Field capacity versus loss weight.}
Mean LPIPS drops from 0.329 without the field to 0.261 with the shared
image loss alone. Adding the auxiliary weight changes it to 0.260. The
0.379 result answers a different question: supervising \(D_\theta\)
\emph{itself} toward \(Y\) asks it to reproduce colors that the base
already supplies. It is not the result of supervising the composed image
toward \(Y\).
\panel{Inherited losses in the mesh branch}
The field trains alongside the mesh in both optimization stages. The outdoor
schedule applies to Mip-NeRF360 outdoor scenes and Tanks and Temples; the
indoor schedule applies to the other Mip-NeRF360 scenes and Deep Blending.
The following weights multiply the inherited terms in main Eq.~(10).
\begin{sheettable}
\begin{tabular*}{\linewidth}{@{\extracolsep{\fill}}lrrrr@{}}
\toprule
 & \multicolumn{2}{c}{Outdoor} & \multicolumn{2}{c}{Indoor}\\
\cmidrule(lr){2-3}\cmidrule(l){4-5}
Term & Weight & Steps & Weight & Steps\\\midrule
\(\mathcal L_o\) & \(1.9\times10^{-6}\) & \(<5\mathrm{k}\) & 0 & ---\\
\(\mathcal L_z\) & \(2.5\times10^{-4}\) & \(>12\mathrm{k}\) & \(2.5\times10^{-4}\) & \(>12\mathrm{k}\)\\
\(\mathcal L_d\) & \(10^{-2}\to10^{-3}\) & \(0\)--\(30\mathrm{k}\) & 0 & ---\\
\(\mathcal L_n^{\rm self}\) & \(5\times10^{-5}\) & \(>5\mathrm{k}\) & \(10^{-5}\) & \(>12\mathrm{k}\)\\
\(\mathcal L_n^{\rm sup}\) & \(10^{-2}\) & \(>5\mathrm{k}\) & \(10^{-2}\) & \(>12\mathrm{k}\)\\
\bottomrule
\end{tabular*}
\end{sheettable}
The depth weight decays exponentially when inverse depth is available;
the supervised-normal term requires estimated normals. The schedules do
not change the auxiliary coefficient or the grid penalty.
\begin{table*}[!t]
\begin{minipage}[c]{.49\textwidth}\centering\small\setlength{\tabcolsep}{2pt}
\begin{tabular*}{\linewidth}{@{\extracolsep{\fill}}lrrr@{}}
\toprule Method & LPIPS $\downarrow$ & Script FPS $\uparrow$ & Train h $\downarrow$\\
\midrule
MS 4M & .329 & 33.31 & 0.70\\
MS 5M & .325 & 31.00 & 0.76\\
MS 8M & .319 & 29.12 & 0.86\\
MS 10M & .319 & 28.11 & 0.86\\
BVI & .260 & 8.85 & 2.11\\
\bottomrule
\end{tabular*}
\tcaption{Quality, training time and logged render-script throughput; equal-scene means on one A100 per run.}{tab:supp_cost_frontier}
\end{minipage}\hfill
\begin{minipage}[c]{.45\textwidth}
\centering
\includegraphics[width=.84\linewidth]{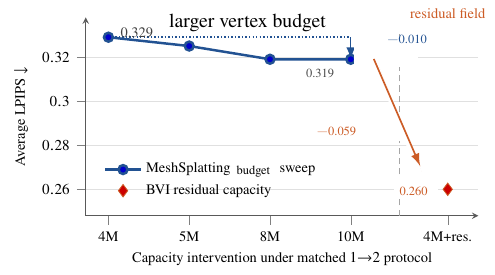}
\fcaption{All-scene LPIPS as the MS vertex budget increases. BVI is a separate model, not another point on the budget sweep.}{fig:supp_mesh_density_saturation}
\end{minipage}
\par\medskip
\centering\small\setlength{\tabcolsep}{2pt}
\begin{tabular*}{\linewidth}{@{\extracolsep{\fill}}l*{12}{r}@{}}
\toprule
& \multicolumn{3}{c}{Mip-NeRF360} & \multicolumn{3}{c}{Tanks and Temples} & \multicolumn{3}{c}{Deep Blending} & \multicolumn{3}{c}{All 13 scenes}\\
\cmidrule(lr){2-4}\cmidrule(lr){5-7}\cmidrule(lr){8-10}\cmidrule(l){11-13}
 & P & S & L & P & S & L & P & S & L & P & S & L\\
\midrule
MS 4M  &24.56&.717&.337&20.35&.745&.291&26.94&.846&.335&24.28&.741&.329\\
MS 5M  &24.60&.722&.330&20.28&.743&.293&26.85&.844&.335&24.28&.744&.325\\
MS 8M  &24.61&.727&.322&20.17&.739&.296&27.05&.846&.333&24.30&.747&.319\\
MS 10M &24.64&.727&.321&20.18&.737&.298&26.93&.845&.334&24.31&.747&.319\\
BVI    &25.09&.758&.257&20.80&.771&.234&27.25&.861&.296&24.76&.776&.260\\
\bottomrule
\end{tabular*}
\caption{Quality at matched \(1{\to}2\) scales. Only the four MS rows vary the vertex budget. P: PSNR (dB, higher); S: SSIM (higher); L: LPIPS (lower). The last column group averages 13 scenes, not three dataset means.}\label{tab:supp_mesh_density_summary}
\end{table*}
\section{Adding Vertices or Sampling Within Faces}
A denser mesh gives vertex colors more places to vary. How much does
that recover at the same rasterization scale? We train MeshSplatting (MS)
at \(1\times\) and evaluate at \(2\times\), raising only its configured
vertex budget from 4M to 10M. These are limits, not final vertex counts.
Mean LPIPS falls from .329 to .319, versus .260 for the separately trained
BVI model (Figure~\ref{fig:supp_mesh_density_saturation}).
The MS trend is not uniform: from 4M to 10M, LPIPS improves on Mip-NeRF360
(.337 to .321) but worsens on Tanks and Temples (.291 to .298;
Table~\ref{tab:supp_mesh_density_summary}).

\lead{Resolution changes the comparison.}
Main Table~2 instead tests MS at its native \(4{\to}4\) scale. Increasing
its budget from 4M to 10M changes PSNR/SSIM/LPIPS from 24.44/.748/.319
to 24.49/.755/.307. Comparing that row with BVI at \(1{\to}2\) changes
both the model and the scale; it does not isolate the field's effect.

\panel{The cost of the field at render time}
Table~\ref{tab:supp_cost_frontier} times the full render script.
To measure image generation alone, we timed RGB rendering and downsampling
after warmup on the same cameras and GPU, excluding file I/O and training
diagnostics (378 views; affine BVI queries). The figures below average
per-scene frame rates and per-scene memory peaks.
\begin{sheettable}
\begin{tabular*}{\linewidth}{@{\extracolsep{\fill}}lrrrr@{}}
\toprule
 & Image-only & \multicolumn{3}{c}{Memory (GiB)}\\
\cmidrule(l){3-5}
Method & FPS & Allocated & Reserved & Process\\\midrule
MS & 97.19 & 2.36 & 2.99 & 3.52\\
BVI & 13.46 & 4.58 & 9.61 & 10.13\\
\bottomrule
\end{tabular*}
\end{sheettable}
The image-only comparison is MS 4M versus BVI. Reserved memory includes
the allocator cache; sampled process memory can miss brief peaks. On disk,
the MS 4M, MS 10M and BVI checkpoints used in main Table~2 occupy
702.9, 902.3 and 805.0 MiB, respectively.
Throughput varies by scene: BVI renders \emph{garden} at 8.34 FPS and
\emph{train} at 29.28 FPS (MS: 72.70 and 146.97, respectively).\par
\lead{Environment.}
One A100-PCIE-40GB per run; dual Xeon Gold 5218R, 187 GiB RAM, Ubuntu 20.04.5.
The environment used Python 3.11.15, PyTorch 2.7.1+cu126, torchvision 0.22.1,
CUDA toolkit 12.9, driver 535.129.03, NumPy 2.4.4 and LPIPS 0.1.4.

\section{Adding to or Replacing a Triangle's Color}
Does a field fit a frozen mesh better by correcting the selected triangle's
color or by predicting that color outright? For each scene, we freeze the
same BVI mesh, opacity and vertex colors. Two fresh fields start from
identical weights and see the same cameras for 30k updates, with the same
perspective-correct queries and image and grid losses. Neither gets an
auxiliary target.

At an eligible sample, addition changes the base by \(w^\star\Delta c\);
replacement by \(w^\star(c_{\rm abs}-c^b_{T^\star})\), subtracting the
selected triangle's color before inserting its prediction. Neither changes
the other triangles' colors. If \(c_{\rm abs}=c^b_{T^\star}+\Delta c\),
they give the same RGB: the test is about fitting, not the possible
colors at one sample.

Consider a sample whose base rendering already matches the target.
Addition preserves that match with a zero correction. Replacement has
to reproduce the selected triangle's stored color to leave the image
unchanged. The frozen mesh supplies this color in both fits; only
addition carries it into the result without asking the field to predict it.
For samples below the contribution threshold, both rules return the base
rendering unchanged.
After the same 30k updates, the fixed-mesh fits average .265 LPIPS
with addition and .273 with replacement across the 13 scenes
(Table~\ref{tab:replacement}).
\begin{sheettable}
\begin{tabular*}{\linewidth}{@{\extracolsep{\fill}}lrrr@{}}
\toprule Variant & PSNR \(\uparrow\) & SSIM \(\uparrow\) & LPIPS \(\downarrow\)\\\midrule
Addition (fixed) & 24.648 & .766 & .265\\
Replacement (fixed) & 24.113 & .758 & .273\\
Replacement (joint) & 24.156 & .771 & .267\\\bottomrule
\end{tabular*}
\tcaption{Color fitting, equal weight per scene. Only the first two rows form a matched pair (same frozen mesh, no auxiliary loss). Joint replacement learns a new mesh with affine queries.}{tab:replacement}
\end{sheettable}
\begin{sheettable}
\setlength{\tabcolsep}{1pt}
\begin{tabular*}{\linewidth}{@{\extracolsep{\fill}}lrrr rrr@{}}
\toprule &\multicolumn{3}{c}{Residual, fixed mesh}&\multicolumn{3}{c}{Replacement, fixed mesh}\\
\cmidrule(lr){2-4}\cmidrule(l){5-7}
Scene & PSNR & SSIM & LPIPS & PSNR & SSIM & LPIPS\\\midrule
bicycle & 23.16 & 0.653 & 0.312 & 22.88 & 0.641 & 0.333 \\
flowers & 19.05 & 0.483 & 0.381 & 18.94 & 0.475 & 0.388 \\
garden & 25.28 & 0.786 & 0.181 & 24.94 & 0.784 & 0.186 \\
stump & 25.15 & 0.692 & 0.310 & 24.77 & 0.679 & 0.333 \\
treehill & 20.42 & 0.538 & 0.377 & 20.32 & 0.526 & 0.385 \\
room & 28.34 & 0.901 & 0.210 & 27.65 & 0.897 & 0.214 \\
counter & 26.63 & 0.876 & 0.217 & 25.67 & 0.864 & 0.224 \\
kitchen & 28.12 & 0.900 & 0.160 & 27.12 & 0.890 & 0.171 \\
bonsai & 28.79 & 0.915 & 0.206 & 27.38 & 0.904 & 0.217 \\
\midrule
truck & 22.15 & 0.781 & 0.225 & 21.43 & 0.758 & 0.249 \\
train & 18.89 & 0.715 & 0.285 & 18.47 & 0.706 & 0.290 \\
\midrule
drjohnson & 26.74 & 0.846 & 0.314 & 26.51 & 0.852 & 0.301 \\
playroom & 27.69 & 0.867 & 0.268 & 27.39 & 0.872 & 0.252 \\
\bottomrule
\end{tabular*}
\end{sheettable}
\removelastskip\nopagebreak
{\tcaption{Fixed-mesh pair from Table~\ref{tab:replacement}, by scene. Horizontal rules separate Mip-NeRF360, Tanks and Temples, and Deep Blending.}{tab:paired_scenes}\par
 \unskip\kern-\prevdepth}
\lead{Where addition helps.}
In Table~\ref{tab:paired_scenes}, addition improves PSNR on all 13 scenes
and SSIM and LPIPS on 11. Both exceptions are in
Deep Blending: replacement yields .276 LPIPS there versus .291 for addition.
These fits condition on a base previously trained with an
additive field.

\lead{Joint training changes more than the color rule.}
The last row of Table~\ref{tab:replacement}, labeled Replacement in main
Table~1, learns geometry and appearance from scratch. Two of the 13 affine
runs (\emph{stump}, \emph{truck}) used
a guard against zero projected triangle area. The full BVI result in main
Table~1 (.260 LPIPS) also used the auxiliary term, and the original renderer
binary is unverified. The difference is not a paired joint-training effect.

\panel{Removing all vertex color}
The absolute-field control removes all vertex SH, not just the selected
triangle's RGB. Holding geometry and opacity fixed, we refit the field for
30k steps. The rendered color is
\[
 C_{\rm abs}=\mathrm{area}\!\left[T_{\rm end}C_{\rm bg}
       +m w^\star c_{\rm abs}\right].
\]
Here \(T_{\rm end}\) is final transmittance and \(m\) marks an eligible
carrier (\(w^\star>0.1\)). Unselected triangles still affect visibility
but supply no RGB. Both fields have 67,118,256 registered scalars (including
176 unused biases); disabling degree-3 RGB SH removes 48 active
coefficients per vertex.
\begin{sheettable}
\begin{tabular*}{\linewidth}{@{\extracolsep{\fill}}lrrr@{}}
\toprule Dataset & PSNR \(\uparrow\) & SSIM \(\uparrow\) & LPIPS \(\downarrow\)\\\midrule
Mip-NeRF360 & 24.41 & .740 & .273\\
Tanks and Temples & 19.99 & .732 & .269\\
Deep Blending & 26.95 & .862 & .278\\\midrule
All 13 scenes & 24.120 & .757 & .273\\\bottomrule
\end{tabular*}
\tcaption{Absolute field without vertex color. Its mean LPIPS rounds to the same .273 as fixed-mesh local replacement in Table~\ref{tab:replacement}, despite the different rendering rules.}{tab:absolute_field}
\end{sheettable}

\section{Mesh Density versus Query Spacing}
At \(1{\to}2\), BVI has higher SSIM and lower LPIPS than MS 10M on
each of the 13 scenes (Table~\ref{tab:budget_scenes}). PSNR does not
always follow: on \emph{flowers}, MS 10M scores 19.22 dB to BVI's
18.99 dB. On \emph{kitchen}, all four MS budgets give .242 LPIPS,
whereas BVI gives .162. The budget rows are separate model fits, not
different renderings of a single mesh.

The pooled LPIPS in Table~\ref{tab:supp_mesh_density_summary} hides two
opposite trends. On \emph{bicycle}, raising the MS budget from 4M to 8M
lowers LPIPS from .402 to .369. The 10M fit also gives .369 to three
decimal places, while BVI reaches .303. On \emph{train}, each increase
in the MS budget raises LPIPS: .334, .337, .340 and .343 in budget order.
BVI gives .281 on the same held-out views. Each scene has the same
weight in the pooled mean, regardless of which way its LPIPS changes.

The vertex budget controls how many vertices MS can allocate across
the scene. It does not specify how many fall on a particular visible
surface. Within each projected triangle, MS still interpolates the
three vertex attributes. Two eligible samples on the same face share
those attributes but usually have different barycentric coordinates.
BVI uses those coordinates to locate each sample on the surface and
queries the field separately at the two locations.
\begin{sheettable}
\begin{tabular*}{\linewidth}{@{\extracolsep{\fill}}llrrrrr@{}}
\toprule Scene & Metric & 4M & 5M & 8M & 10M & BVI\\\midrule
bicycle & PSNR & 22.74 & 22.85 & 23.05 & 23.04 & 23.33 \\
 & SSIM & 0.610 & 0.619 & 0.636 & 0.636 & 0.665 \\
 & LPIPS & 0.402 & 0.392 & 0.369 & 0.369 & 0.303 \\
\addlinespace[1pt]
flowers & PSNR & 19.22 & 19.16 & 19.24 & 19.22 & 18.99 \\
 & SSIM & 0.473 & 0.477 & 0.483 & 0.483 & 0.496 \\
 & LPIPS & 0.435 & 0.430 & 0.420 & 0.420 & 0.378 \\
\addlinespace[1pt]
garden & PSNR & 24.42 & 24.50 & 24.60 & 24.59 & 25.33 \\
 & SSIM & 0.723 & 0.730 & 0.737 & 0.738 & 0.787 \\
 & LPIPS & 0.273 & 0.261 & 0.250 & 0.249 & 0.180 \\
\addlinespace[1pt]
stump & PSNR & 24.85 & 24.95 & 25.17 & 25.15 & 25.29 \\
 & SSIM & 0.670 & 0.677 & 0.689 & 0.689 & 0.712 \\
 & LPIPS & 0.369 & 0.361 & 0.343 & 0.343 & 0.287 \\
\addlinespace[1pt]
treehill & PSNR & 20.68 & 20.69 & 20.55 & 20.62 & 21.00 \\
 & SSIM & 0.534 & 0.539 & 0.548 & 0.548 & 0.577 \\
 & LPIPS & 0.468 & 0.457 & 0.437 & 0.437 & 0.361 \\
\addlinespace[1pt]
room & PSNR & 28.21 & 28.25 & 27.83 & 28.22 & 28.36 \\
 & SSIM & 0.874 & 0.874 & 0.870 & 0.874 & 0.901 \\
 & LPIPS & 0.270 & 0.269 & 0.274 & 0.269 & 0.214 \\
\addlinespace[1pt]
counter & PSNR & 26.25 & 26.18 & 26.21 & 26.22 & 26.59 \\
 & SSIM & 0.848 & 0.849 & 0.849 & 0.849 & 0.874 \\
 & LPIPS & 0.278 & 0.278 & 0.278 & 0.278 & 0.223 \\
\addlinespace[1pt]
kitchen & PSNR & 26.94 & 26.89 & 26.89 & 26.94 & 28.07 \\
 & SSIM & 0.848 & 0.848 & 0.848 & 0.848 & 0.897 \\
 & LPIPS & 0.242 & 0.242 & 0.242 & 0.242 & 0.162 \\
\addlinespace[1pt]
bonsai & PSNR & 27.70 & 27.90 & 27.96 & 27.79 & 28.80 \\
 & SSIM & 0.875 & 0.880 & 0.881 & 0.877 & 0.915 \\
 & LPIPS & 0.292 & 0.283 & 0.282 & 0.283 & 0.209 \\
\midrule
truck & PSNR & 22.11 & 22.05 & 21.96 & 21.94 & 22.69 \\
 & SSIM & 0.792 & 0.790 & 0.788 & 0.786 & 0.819 \\
 & LPIPS & 0.249 & 0.250 & 0.251 & 0.253 & 0.188 \\
\addlinespace[1pt]
train & PSNR & 18.59 & 18.52 & 18.39 & 18.42 & 18.92 \\
 & SSIM & 0.698 & 0.695 & 0.691 & 0.688 & 0.724 \\
 & LPIPS & 0.334 & 0.337 & 0.340 & 0.343 & 0.281 \\
\midrule
drjohnson & PSNR & 26.41 & 26.46 & 26.48 & 26.40 & 26.77 \\
 & SSIM & 0.834 & 0.834 & 0.834 & 0.833 & 0.851 \\
 & LPIPS & 0.364 & 0.364 & 0.364 & 0.365 & 0.323 \\
\addlinespace[1pt]
playroom & PSNR & 27.48 & 27.23 & 27.63 & 27.47 & 27.73 \\
 & SSIM & 0.857 & 0.854 & 0.857 & 0.856 & 0.871 \\
 & LPIPS & 0.305 & 0.306 & 0.302 & 0.303 & 0.269 \\
\bottomrule
\end{tabular*}
\tcaption{Scene means behind Table~\ref{tab:supp_mesh_density_summary}, grouped by dataset; 4M--10M denote MS vertex budgets. Each scene is one observation in the pooled mean.}{tab:budget_scenes}
\end{sheettable}

\lead{Vertex density is not field query density.}
In main Table~4, four anchors share coefficients within each face. At
barycentric coordinates \(\beta\), the vertex weights are \(\beta_i-\eta\)
and the centroid weight is \(3\eta\), with \(\eta=\min_i\beta_i\).
At a vertex, the decoder output for that vertex gets all the weight.
At the centroid, the centroid output gets all the weight. Between
these anchors, the sample interpolates their coefficients instead
of querying the field at its own location.
Forcing this rule at test time reproduces the rounded four-anchor result
(47\% of queries, .370 LPIPS); it does not test coarse retraining. Main
Table~5 changes the carrier instead. The training protocol for its top-two
variant is unverified.

\setlength{\parskip}{0pt plus 2pt}
\setlength{\smallskipamount}{3pt plus 5pt minus 1pt}
\section{Separating Appearance from Geometry}
\begin{sheettable}
\centering
\includegraphics[width=\linewidth]{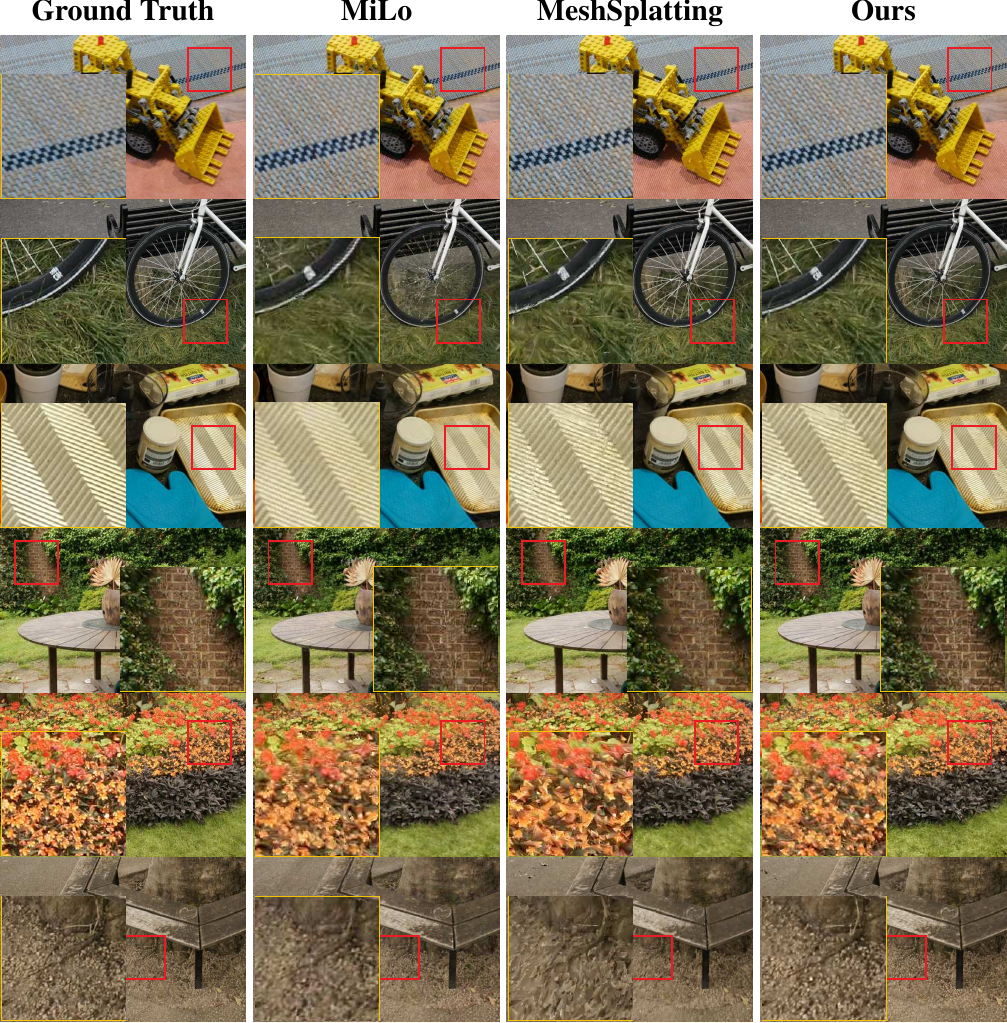}
\fcaption{Held-out views supplementing main Figure~4. Compare spokes, foliage and texture in the marked regions across columns: ground truth, MiLo (reference), matched MS and BVI. These are separately fitted models.}{fig:supp_high_frequency_comparison}
\end{sheettable}
A sharper edge in Figure~\ref{fig:supp_high_frequency_comparison} could
come from a better surface or from better color on that surface. To test
the latter, we render the same BVI checkpoint with and without its field,
keeping geometry, opacity and cameras fixed. Because the stored vertex
colors learned alongside the field, we also refit only vertex SH for 30k
steps with the field off. Table~\ref{tab:toggle_refit} uses the same affine
renderer for all three outputs. The comparison isolates an appearance
effect; it does not measure the share of the full-system gain due to
geometry.
\begin{sheettable}
\begin{tabular*}{\linewidth}{@{\extracolsep{\fill}}llrrr@{}}
\toprule Output & Extra fitting & PSNR & SSIM & LPIPS\\\midrule
Field off & None & 23.182 & .655 & .389\\
SH-only refit & SH, 30k steps & 24.130 & .715 & .354\\
Field on & None & 24.692 & .773 & .264\\\bottomrule
\end{tabular*}
\tcaption{Fixed BVI geometry and visibility, 13 equal-weight scenes (378 held-out views). The SH refit recovers some quality, but field on has better SSIM and LPIPS on every scene. Only \emph{flowers} favors the refit in PSNR.}{tab:toggle_refit}
\end{sheettable}

\lead{A mesh trained without a field.}
We freeze the mesh, opacity and vertex SH of the MS \emph{bicycle}
checkpoint. After 30k additional updates to a fresh field without
auxiliary supervision, PSNR/SSIM/LPIPS on the same 25 held-out views
changes from 22.741/.610/.402 to 23.034/.650/.316.

\section{Missing Surfaces and Changing Carriers}
On \emph{drjohnson}, a gap interrupts a ceiling that is continuous in the
reference (Figure~\ref{fig:supp_unsupported_surface_failure}). The field
can change the color of a contributing triangle, but cannot supply a
surface where the mesh provides none.
\begin{sheettable}
\centering
\includegraphics[width=\linewidth]{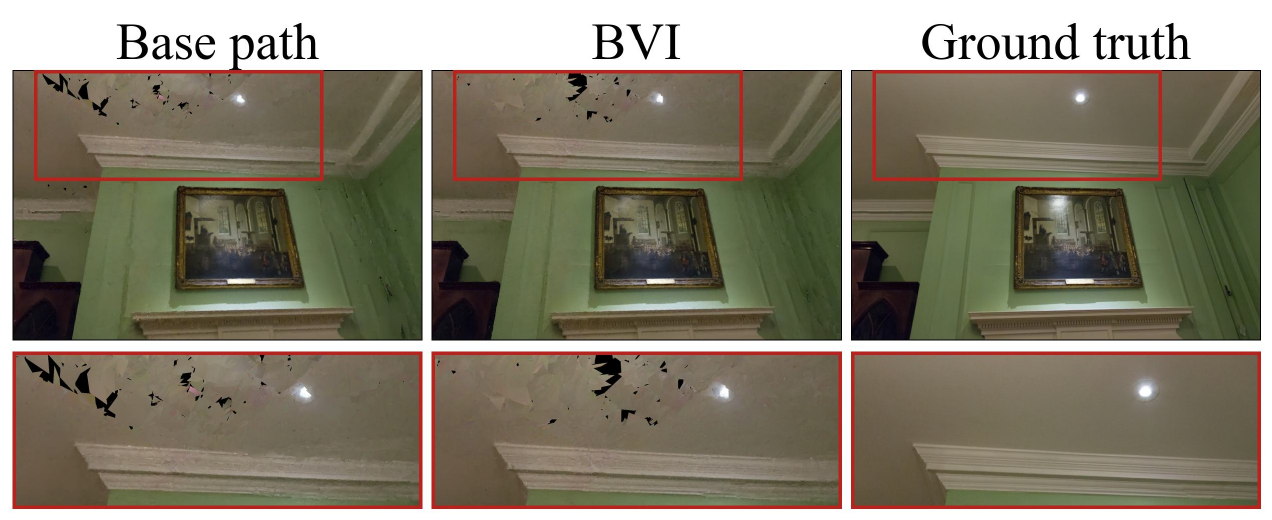}
\fcaption{Unsupported ceiling region on \emph{drjohnson}. Full views locate the defect; the enlarged region shows it in both the base and combined images.}{fig:supp_unsupported_surface_failure}
\end{sheettable}
\panel{Appearance along nearby camera paths}
Camera motion can change the triangle with largest \(w_T\) or move its
weight across the 0.1 gate (main Figure~5). With perspective-correct
queries, we inspected two paths per scene: 19 poses on the full path and
33 on a local path spanning \(0.17^\circ\)--\(2.51^\circ\).
\begin{sheettable}
\centering\small
\setlength{\tabcolsep}{1pt}
\begin{tabular}{@{}rccc@{}}
Frame & Base & Combined & Correction\\
\multicolumn{4}{l}{\emph{bicycle}}\\
0 & \includegraphics[viewport=0 1019 600 1284,clip,width=.26\linewidth]{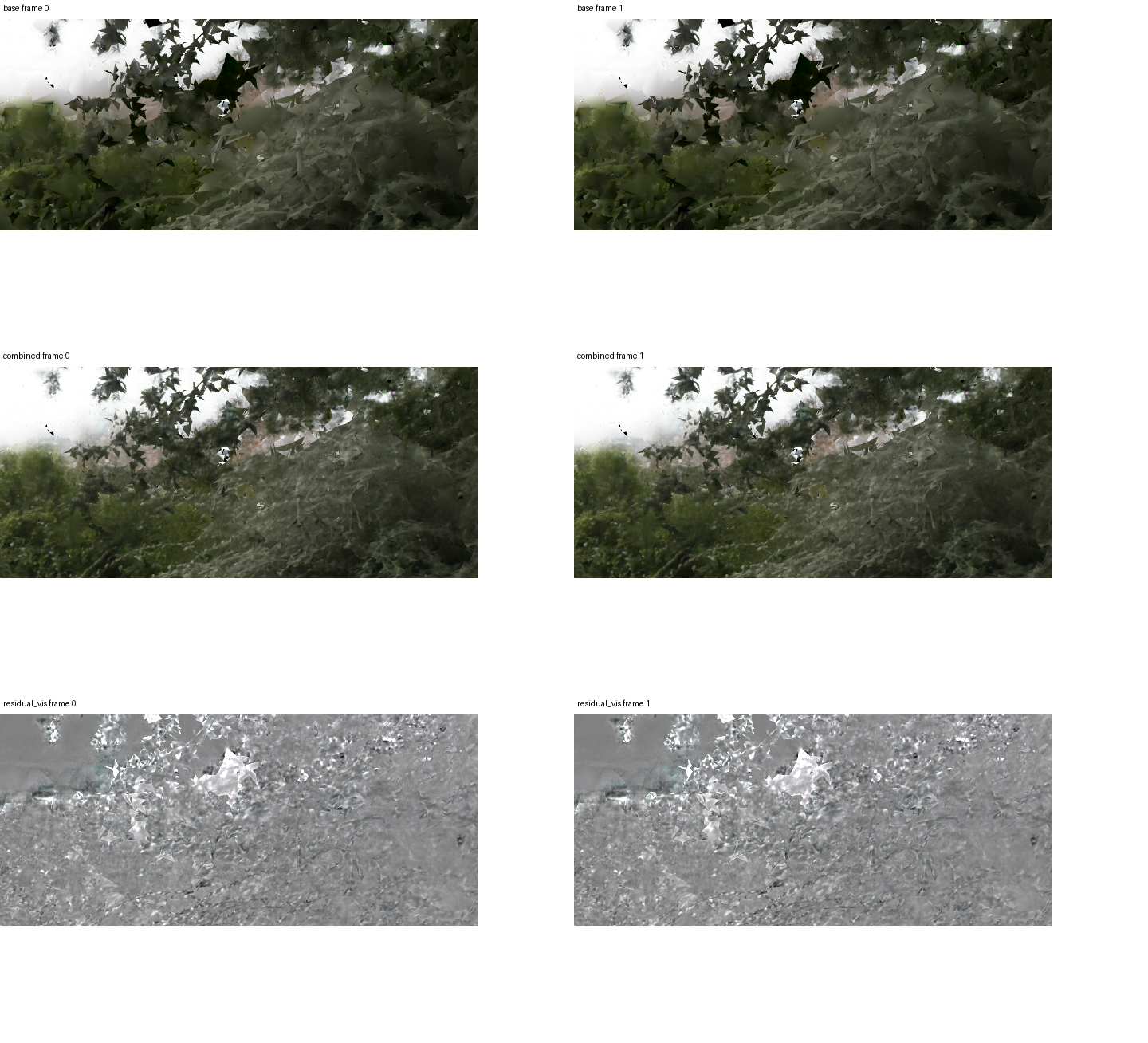} & \includegraphics[viewport=0 583 600 848,clip,width=.273\linewidth]{figures/bicycle-path.png} & \includegraphics[viewport=0 147 600 412,clip,width=.273\linewidth]{figures/bicycle-path.png} \\
1 & \includegraphics[viewport=720 1019 1320 1284,clip,width=.273\linewidth]{figures/bicycle-path.png} & \includegraphics[viewport=720 583 1320 848,clip,width=.273\linewidth]{figures/bicycle-path.png} & \includegraphics[viewport=720 147 1320 412,clip,width=.273\linewidth]{figures/bicycle-path.png} \\
\multicolumn{4}{l}{\emph{drjohnson}}\\
31 & \includegraphics[viewport=0 956 333 1284,clip,width=.273\linewidth]{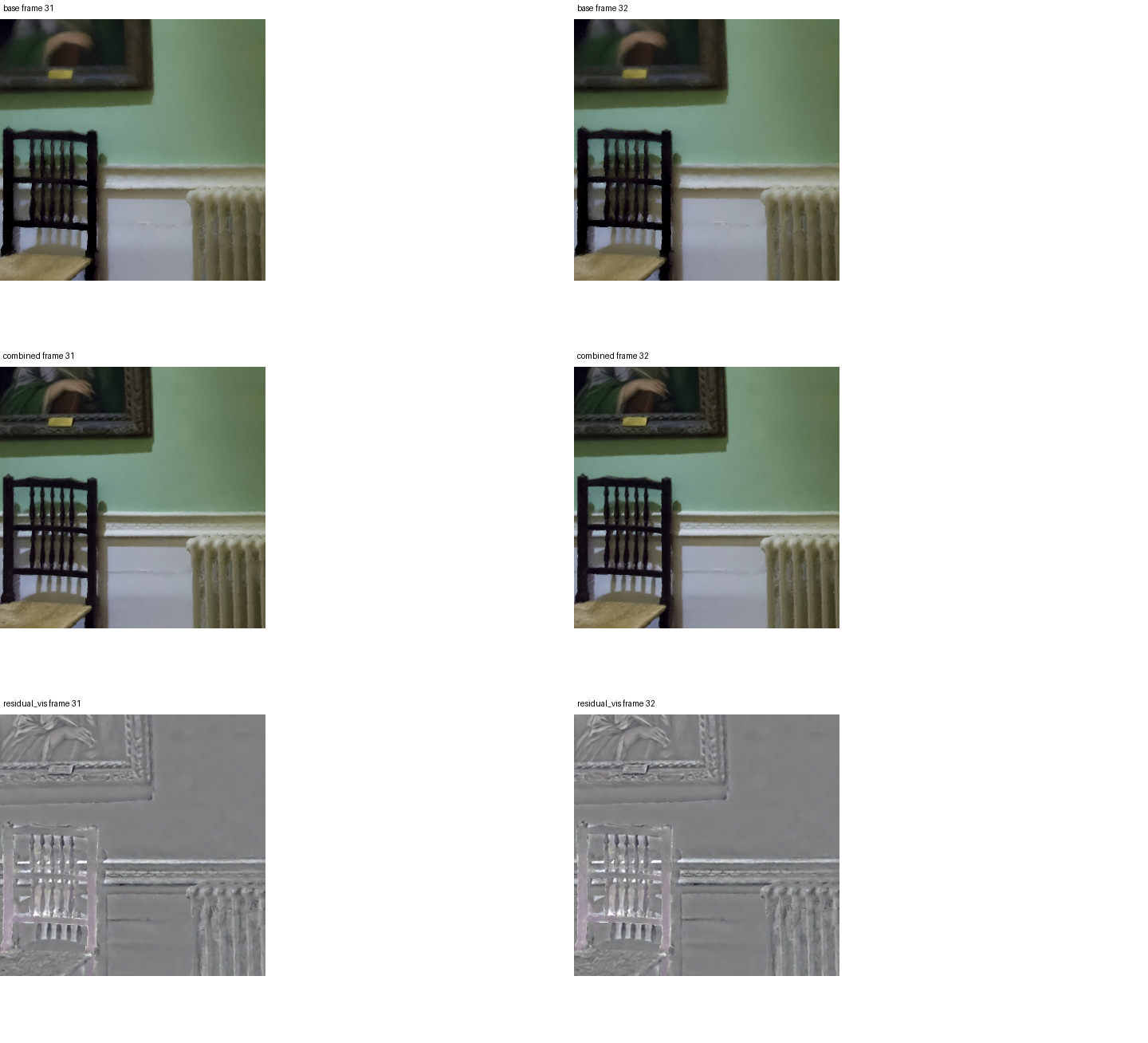} & \includegraphics[viewport=0 520 333 848,clip,width=.273\linewidth]{figures/drjohnson-path.png} & \includegraphics[viewport=0 84 333 412,clip,width=.273\linewidth]{figures/drjohnson-path.png} \\
32 & \includegraphics[viewport=720 956 1053 1284,clip,width=.273\linewidth]{figures/drjohnson-path.png} & \includegraphics[viewport=720 520 1053 848,clip,width=.273\linewidth]{figures/drjohnson-path.png} & \includegraphics[viewport=720 84 1053 412,clip,width=.273\linewidth]{figures/drjohnson-path.png} \\
\end{tabular}
\fcaption{Two local paths. We show the adjacent pair with the largest mean unwarped correction change on each path and crop around its most changed tile. Correction RGB is \(\mathrm{clip}(0.5+2D_\theta,0,1)\); gray means zero correction, not zero error.}{fig:path_pairs}
\end{sheettable}
We saw no clear jump specific to the correction on the inspected paths.
Even the largest unwarped changes (Figure~\ref{fig:path_pairs}) include
motion and occlusion; they do not establish continuity at a carrier switch.

\par\pagebreak

\end{document}